\pdfoutput=1
\documentclass[10pt]{article}
\usepackage[letterpaper,margin=1in]{geometry}
\usepackage[T1]{fontenc}
\usepackage{mathptmx}
\usepackage[scaled=0.9]{helvet}
\usepackage{courier}
\usepackage{amsmath,amssymb}
\usepackage{booktabs,multirow,array,longtable}
\usepackage{graphicx,xcolor}
\usepackage{tikz}
\usetikzlibrary{positioning,arrows.meta,fit,backgrounds,calc}
\usepackage{pgfplots}
\pgfplotsset{compat=1.17}
\usepackage[font=small,labelfont=bf]{caption}
\usepackage{enumitem}
\usepackage{microtype}
\usepackage[numbers,sort&compress]{natbib}
\usepackage{fancyhdr}
\usepackage[colorlinks=true,linkcolor=black,citecolor=black,urlcolor=blue!65!black]{hyperref}
\definecolor{ours}{RGB}{31,94,166}
\definecolor{base}{RGB}{190,120,40}

\newcommand{\BelowForty}{10}
\newcommand{\FailDied}{1}
\newcommand{\FailGoal}{96}
\newcommand{\FailGrasp}{63}
\newcommand{\FailNonZero}{370}

\newcommand{\FailSlip}{5}
\newcommand{\FailSteps}{205}
\newcommand{\FailTasks}{65}

\newcommand{\GPosTask}{94.05}

\newcommand{\NoDefect}{95.23}
\newcommand{\NonZero}{96.21}
\newcommand{\NonZeroCount}{9{,}380}
\newcommand{\PEnv}{93.5}
\newcommand{\PObj}{90.4}
\newcommand{\PPos}{94.5}
\newcommand{\PSem}{97.1}
\newcommand{\PTask}{93.6}
\newcommand{\Perfect}{130}
\newcommand{\RepCount}{146/150}
\newcommand{\RepDone}{1}
\newcommand{\RepObjEnvTwo}{50/50}
\newcommand{\RepPct}{97.3}
\newcommand{\RepTenObjNine}{46/50}
\newcommand{\RepTenTaskEight}{50/50}
\newcommand{\RepTotal}{95.26}

\newcommand{\SLong}{86.0}

\newcommand{\SixteenCell}{93.9}
\newcommand{\Total}{93.80}



\title{\vspace{-0.6in}\textbf{One Look Is All You Need}\\[4pt]
\large Robot Manipulation Without Memorization: 93.8\% on LIBERO-PRO}
\author{\textbf{Aarav Jaisingh}\\
Prolabs Robotics, Bengaluru, India\\
\texttt{aaravjaisingh@gmail.com}\\[2pt]
\small Official logs and videos of all 10{,}000 episodes, sealed plans and code:\\ \footnotesize\href{https://github.com/Aarav-111/Humanoid-Operating-System/tree/main/Benchmarks/LIBERO-PRO/K9D-v2}{\texttt{github.com/Aarav-111/Humanoid-Operating-System/tree/main/Benchmarks/LIBERO-PRO/K9D-v2}}}
\date{\small Preprint, December 2026}

\fancypagestyle{verify}{\fancyhf{}%
  \fancyhead[R]{\small\thepage}%
  \fancyfoot[C]{\scriptsize Verify all 10{,}000 episodes: \href{https://github.com/Aarav-111/Humanoid-Operating-System/tree/main/Benchmarks/LIBERO-PRO/K9D-v2}{\nolinkurl{github.com/Aarav-111/Humanoid-Operating-System/tree/main/Benchmarks/LIBERO-PRO/K9D-v2}}}}
\newsavebox{\verifybox}
\begin{document}
\maketitle
\thispagestyle{verify}

\begin{abstract}
The dominant robot manipulation policies are vision-language-action (VLA) models that map camera images and an
instruction directly to motor commands, after training on large sets of robot demonstrations. On LIBERO-PRO, which
perturbs the objects, their positions, the instruction, the task and the environment of the LIBERO benchmark, these
models fall to between 40\% and 73\% overall, and most of them reach almost zero when the objects are simply moved.
We propose K9D-v2, a simple architecture based solely on \emph{grounding}, dispensing with learned motor policies
entirely. A language model reads each task once, from its first camera frame, and names the objects and the steps.
In every episode the named objects are found again in 3D from the robot's own cameras, and general skills act on them
and check each result. K9D-v2 uses no robot demonstrations, no training on LIBERO data, and no model calls during an
episode. On the full official LIBERO-PRO protocol (200 tasks, 50 official initial states each, 10{,}000 episodes,
frozen code, plans sealed before the run) it achieves \textbf{\Total\%}, improving over the best published VLA result (73\%) by more than 20 points, and it holds between \PObj\% and \PSem\% on every perturbation type, where the
best model on the official leaderboard drops to 11\% under position and task changes. Planning all 203 tasks cost 69 language-model calls
(\$0.61) in total.
\end{abstract}

\begin{lrbox}{\verifybox}\begin{minipage}{0.95\linewidth}\small\raggedright
\textbf{Verify every number yourself.} Everything behind the results is public, in one folder of the repository:
\begin{itemize}[leftmargin=1.2em,itemsep=0pt,topsep=2pt,parsep=0pt]
\item Official evaluation log, one line per episode, all 10{,}000: \href{https://github.com/Aarav-111/Humanoid-Operating-System/blob/main/Benchmarks/LIBERO-PRO/K9D-v2/results/official_eval.jsonl}{\texttt{official\_eval.jsonl}}; run log: \href{https://github.com/Aarav-111/Humanoid-Operating-System/blob/main/Benchmarks/LIBERO-PRO/K9D-v2/results/run_log.txt}{\texttt{run\_log.txt}}; score: \href{https://github.com/Aarav-111/Humanoid-Operating-System/blob/main/Benchmarks/LIBERO-PRO/K9D-v2/results/SCORE.txt}{\texttt{SCORE.txt}}
\item The video of every episode, one folder per task: \href{https://github.com/Aarav-111/Humanoid-Operating-System/tree/main/Benchmarks/LIBERO-PRO/K9D-v2/videos/episodes}{\texttt{videos/episodes}}; the whole run as one film: \href{https://github.com/Aarav-111/Humanoid-Operating-System/tree/main/Benchmarks/LIBERO-PRO/K9D-v2/videos/grid}{\texttt{videos/grid}}; highlights: \href{https://github.com/Aarav-111/Humanoid-Operating-System/blob/main/Benchmarks/LIBERO-PRO/K9D-v2/videos/highlights.mp4}{\texttt{highlights.mp4}}
\item The executor's log of every episode: \href{https://github.com/Aarav-111/Humanoid-Operating-System/tree/main/Benchmarks/LIBERO-PRO/K9D-v2/logs}{\texttt{logs}}
\item The plans, sealed before the run, and every planner call: \href{https://github.com/Aarav-111/Humanoid-Operating-System/blob/main/Benchmarks/LIBERO-PRO/K9D-v2/proof/plans_official.json}{\texttt{plans\_official.json}}, \href{https://github.com/Aarav-111/Humanoid-Operating-System/blob/main/Benchmarks/LIBERO-PRO/K9D-v2/proof/SEAL.txt}{\texttt{SEAL.txt}}, \href{https://github.com/Aarav-111/Humanoid-Operating-System/blob/main/Benchmarks/LIBERO-PRO/K9D-v2/proof/planner_usage.jsonl}{\texttt{planner\_usage.jsonl}}
\item The frozen code and its hashes before and after the run: \href{https://github.com/Aarav-111/Humanoid-Operating-System/tree/main/Benchmarks/LIBERO-PRO/K9D-v2/code}{\texttt{code}}, \href{https://github.com/Aarav-111/Humanoid-Operating-System/blob/main/Benchmarks/LIBERO-PRO/K9D-v2/results/manifest_start.json}{\texttt{manifest\_start.json}}, \href{https://github.com/Aarav-111/Humanoid-Operating-System/blob/main/Benchmarks/LIBERO-PRO/K9D-v2/results/manifest_end.json}{\texttt{manifest\_end.json}}
\item The run report and a step-by-step checking guide: \href{https://github.com/Aarav-111/Humanoid-Operating-System/blob/main/Benchmarks/LIBERO-PRO/K9D-v2/report/K9D-v2_LIBERO-PRO_Report.pdf}{report (PDF)}, \href{https://github.com/Aarav-111/Humanoid-Operating-System/blob/main/Benchmarks/LIBERO-PRO/K9D-v2/README.md\#14-how-to-check-it}{how to check it}
\item The scores, logs, frozen code, report and this paper in one download, ready to cite: \href{https://huggingface.co/datasets/Aarav111/HOS-LIBERO-Pro-Results}{Hugging Face, \texttt{Aarav111/HOS-LIBERO-Pro-Results}}
\end{itemize}
The full list is in Appendix~\ref{app:verify}.
\end{minipage}\end{lrbox}
\begin{center}\fcolorbox{blue!50!black}{blue!4}{\usebox{\verifybox}}\end{center}

{\small\tableofcontents}

\section{Introduction}

Vision-language-action models, in particular OpenVLA~\citep{kim2024openvla}, $\pi_0$~\citep{black2024pi0} and
$\pi_{0.5}$~\citep{pi05}, have been firmly established as the state of the art in learned robot manipulation, and they
report success rates above 90\% on the four suites of LIBERO~\citep{liu2023libero}. Numerous efforts have since
continued to push the boundaries of these end-to-end policies.

LIBERO-PRO~\citep{zhou2025liberopro} asked what these numbers measure. It keeps LIBERO's scenes and tasks but changes,
one at a time, the objects' appearance (Obj), their initial positions (Pos), the wording of the instruction (Sem), the
task itself (Task) and the environment (Env). Under these perturbations the published models collapse: the best total
on the LIBERO-PRO leaderboard is 0.53, and position and task changes bring most models to zero. The authors conclude
that the models largely reproduce memorized trajectories. The best VLA result published since, from a model trained with heavy augmentation, reaches 0.73~\citep{ragevla}.

The inherently memorizing nature of a policy trained on a fixed set of demonstrations precludes this kind of
generalization: when an object starts somewhere new, the remembered trajectory no longer leads to it. Recent work
therefore injects explicit 3D grounding into learned policies~\citep{gam2026,mfmvla2026}, with clear gains (61\% and
69.8\% on LIBERO-PRO's four main perturbation types). The fundamental constraint, however, remains: the motor behaviour
itself is still learned from the demonstrations.

A second line of work points the other way. Since the release of GPT-6 Astra, several groups have used this frontier
language model as a closed-loop robot agent that looks at the scene and decides the next move throughout every
episode. On LIBERO-PRO's position and task perturbations, a GPT-6 Astra planner steering a frozen VLA reports
92.6\%~\citep[Appendix~H]{harnessvla}, while the best VLA reaches 56\% and those on the official leaderboard at most 11\% on the
same perturbations~\citep{zhou2025liberopro,ragevla}. That agent was evaluated on a subset of the benchmark, with ten
initial states per task, so its number is not an official total; but the gap is large enough to suggest that
LIBERO-PRO's difficulty lies in memorization rather than in the tasks themselves, and that systems which reason about
the scene they see may work much better than policies that replay learned motions. K9D-v2 tests this idea at the
other end of the cost scale. Its planner is GPT-6 Luna, OpenAI's low-cost tier, which costs 100 times less per token
than GPT-6 Astra~\citep{openaipricing} and scores 38 (at its maximum reasoning setting) against 52 for GPT-6 Astra (xhigh) on the Artificial Analysis Intelligence
Index~\citep{aaindex}; it is used only before the run, never during an episode. On the same two perturbation types,
K9D-v2 reaches 94.1\% under the full official protocol (all 50 initial states, the official step limits), above the
92.6\% agent, and \Total\% across all five.

In this work we propose K9D-v2, an architecture eschewing learned motor policies and instead relying entirely on
grounding to connect what the robot is asked to do with what it sees. K9D-v2 splits the problem the way a person
would: understand the request once, then do the work while watching the result. A general-purpose language model is
used only for the first part, once per task, before any episode runs. The second part is a perception and skill layer
that sees the scene in 3D, finds the named objects again in every episode, plans each grasp from the measured points,
and checks after every action whether it worked, recovering when it did not. The language model thus needs one look at
each task, its first camera frame; everything after that is measured, not remembered.

K9D-v2 reaches \Total\% on all 10{,}000 episodes of LIBERO-PRO. To the best of our knowledge, it is the first system to exceed 90\% under the full official protocol, and the first whose success stays above 90\% on all five perturbation types. We believe
this is a groundbreaking result for robust manipulation, and Sections~\ref{sec:why} and~\ref{sec:results} set out the
evidence. Our core ideas are:

\begin{enumerate}[leftmargin=*,itemsep=1pt]
\item \textbf{Plan once, ground always.} The language model's answer is a plan over named entities, not a trajectory.
Each entity is re-found in every episode, so a moved object costs nothing (Section~\ref{sec:ground}).
\item \textbf{Geometry instead of demonstrations.} Every grasp, placement and fixture motion is planned from measured
3D points by a small set of general skills, with no task-specific code (Section~\ref{sec:skills}).
\item \textbf{Check everything.} Each skill ends with an explicit check (did it lift, is it still held, did the drawer
move) and a recovery, so most mistakes are caught inside the episode (Section~\ref{sec:checks}).
\item \textbf{A verifiable protocol.} Every official episode run once with frozen code, plans sealed by SHA-256
before the run, development only on random layouts that are never the official initial states, and every episode's
log and video kept and public (Section~\ref{sec:protocol}; an earlier, stopped run is reported in
Section~\ref{sec:transparency}). Every result can be checked against the \href{https://github.com/Aarav-111/Humanoid-Operating-System/blob/main/Benchmarks/LIBERO-PRO/K9D-v2/results/official_eval.jsonl}{official evaluation log} and the \href{https://github.com/Aarav-111/Humanoid-Operating-System/tree/main/Benchmarks/LIBERO-PRO/K9D-v2/videos/episodes}{video of each episode} (Appendix~\ref{app:verify}).
\end{enumerate}

\section{Background}

\paragraph{LIBERO and LIBERO-PRO.} LIBERO~\citep{liu2023libero} provides table-top manipulation tasks in simulation
(MuJoCo~\citep{todorov2012mujoco} through robosuite~\citep{zhu2020robosuite}) with a Franka Panda arm, in four suites:
Spatial, Object, Goal and LIBERO-10 (long horizon). Each task has 50 fixed initial states. LIBERO-PRO adds, for each
suite, five perturbed versions of its ten tasks, for 200 tasks in all, and scores a model by its mean success over the
20 suite-by-perturbation cells. Episodes are limited to 220 (Spatial), 280 (Object), 300 (Goal) and 520 (LIBERO-10)
policy steps.

\paragraph{End-to-end policies.} VLA models map images and an instruction directly to actions after large-scale
pretraining and fine-tuning on LIBERO's demonstrations. Their LIBERO-PRO scores range from 0.40 to 0.53 on the
official leaderboard~\citep{zhou2025liberopro}, and to 0.73 for RageVLA~\citep{ragevla}. Grounded Action
Models~\citep{gam2026} and MFM-VLA~\citep{mfmvla2026} add explicit 3D grounding or an external multimodal model to a
learned policy; MFM-VLA's extension that lets the external model write a code policy reaches 84.4\% on the four main
perturbation types. Tang et al.~\citep{tang2026reasoning} train a reasoning model in simulation and report 62.1\%.

\paragraph{Frontier language models as robot agents.} Another line of work drives the robot with a frontier language
model inside every episode. Harness VLA~\citep{harnessvla} lets a coding agent steer a frozen VLA and other
primitives; with GPT-6 Astra at low reasoning effort as its planner, it reports 92.6\% on LIBERO-PRO's position and
task perturbations (800 episodes: 10 tasks with 10 seeds in each of the 8 cells). Such agents are far stronger than the
VLAs under position and task changes, which supports the idea behind K9D-v2: a system that reasons about the scene it
sees does not depend on where things were during training.

\paragraph{Language models as planners.} Using a language model to choose skills rather than motor commands has a long
line of work: SayCan~\citep{ahn2022saycan} scores skills by affordance, Code as Policies~\citep{liang2023cap} writes
robot programs, and VoxPoser~\citep{huang2023voxposer} composes 3D value maps. Set-of-mark prompting~\citep{yang2023som}
lets a vision-language model refer to image regions by number, which K9D-v2 uses to tie its plan to what the cameras
see. To the best of our knowledge, however, K9D-v2 is the first system to use the language model only before the episodes, planning each task from its first frame, and to solve the rest of every episode by grounding and checked geometric skills alone.

\section{System Architecture}
\label{sec:arch}

\begin{figure}[t]
\centering
\begin{tikzpicture}[
  box/.style={draw, rounded corners=2pt, align=center, font=\footnotesize, minimum height=0.85cm, text width=2.35cm, fill=white},
  arr/.style={-{Stealth[length=2.2mm]}, thick},
  lab/.style={font=\footnotesize\bfseries, align=left}]
\node[box] (ff) {First camera frame\\(episode 0)};
\node[box, below=0.35cm of ff] (seg) {3D segments,\\numbered marks};
\node[box, below=0.35cm of seg, fill=ours!10] (llm) {Planner\\(language model,\\3--5 votes)};
\node[box, below=0.35cm of llm] (plan) {Plan: entities\\+ steps, sealed\\(SHA-256)};
\draw[arr] (ff) -- (seg); \draw[arr] (seg) -- (llm); \draw[arr] (llm) -- (plan);
\begin{scope}[on background layer]
\node[draw, dashed, rounded corners, fit=(ff)(plan), inner sep=6pt, label={[lab]above:Once per task}] (P) {};
\end{scope}
\node[box, right=1.6cm of ff] (cam) {RGB-D cameras,\\hand and finger state};
\node[box, below=0.35cm of cam] (pts) {3D points,\\table, segments};
\node[box, below=0.35cm of pts, fill=ours!10] (gr) {Grounding:\\find each entity\\again};
\node[box, below=0.35cm of gr] (sk) {Skill for the\\next step};
\node[box, right=0.55cm of sk, fill=ours!10] (ck) {Check:\\lifted? held?\\placed? moved?};
\node[box, above=0.35cm of ck] (rc) {Recover, or\\next step};
\draw[arr] (cam) -- (pts); \draw[arr] (pts) -- (gr); \draw[arr] (gr) -- (sk); \draw[arr] (sk) -- (ck);
\draw[arr] (ck) -- (rc); \draw[arr] (rc.west) -- (gr.east);
\begin{scope}[on background layer]
\node[draw, dashed, rounded corners, fit=(cam)(sk)(ck)(rc), inner sep=6pt, label={[lab]above:Every episode (no model calls)}] (E) {};
\end{scope}
\draw[arr, ours] (plan.east) -- ++(0.45,0) |- (gr.west);
\end{tikzpicture}
\caption{The K9D-v2 architecture. Left: the planner, run once per task before any episode. Right: the executor, run
in every episode. The plan names entities, not positions; the executor finds them again in each new layout.}
\label{fig:arch}
\end{figure}
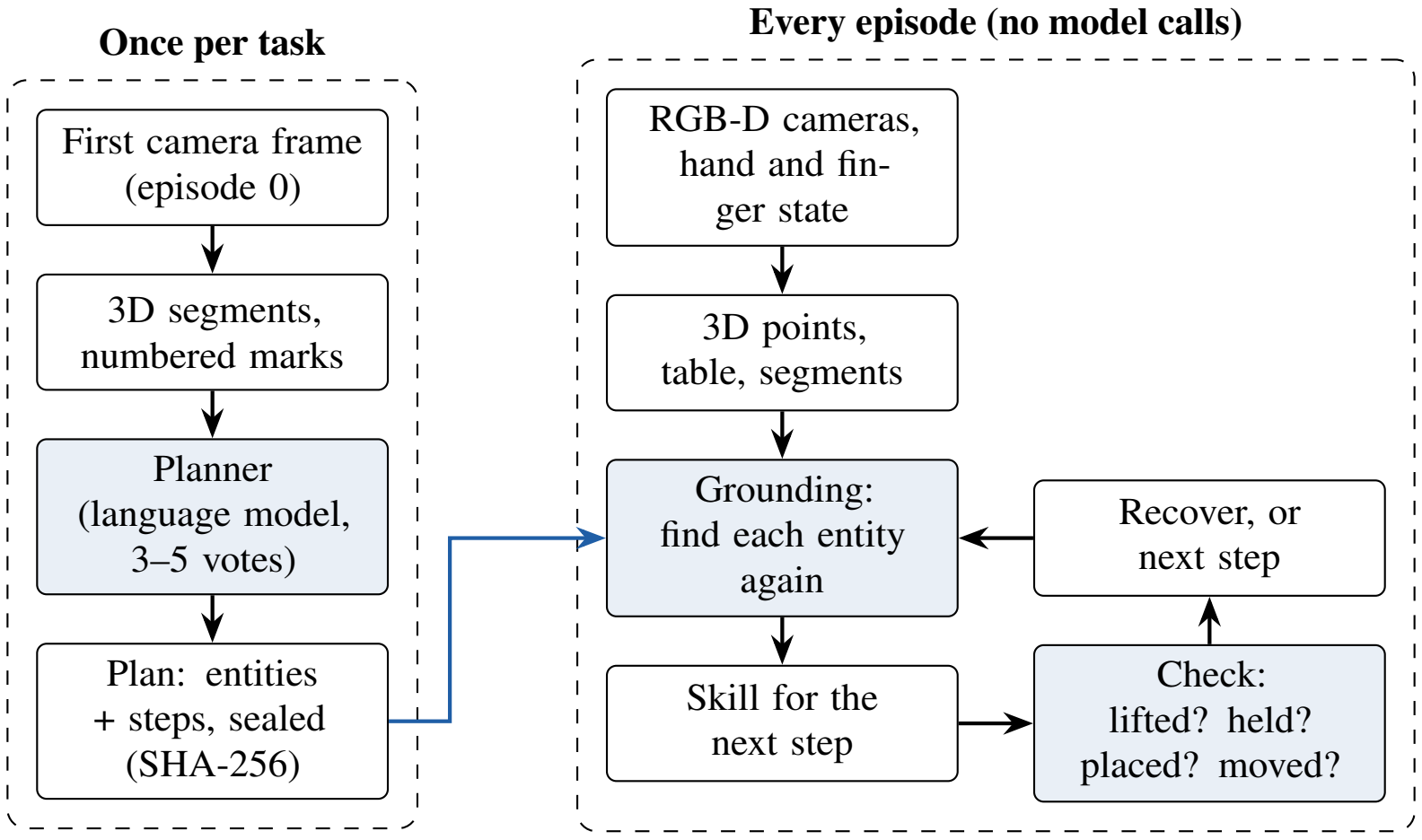

Most competitive manipulation systems have a single network that turns observations into actions at every step.
K9D-v2 instead has a planner-executor structure (Figure~\ref{fig:arch}). The planner runs once per task and maps the
first frame and the instruction to a plan: a set of entities (``the black bowl = segments 4 and 7'') and a sequence of
steps (\texttt{pick}, \texttt{place\_in}, \texttt{place\_on}, \texttt{open}, \texttt{close}, \texttt{turn\_on},
\texttt{push}). Given the plan, the executor runs every episode: it grounds each entity in the current view, executes
the steps with geometric skills, and checks each result.

\subsection{Planner and Executor}
\label{sec:planner}

\paragraph{Planner.} Before the episodes of a task, the first frame of its first episode is turned into numbered 3D
segments. The planner (gpt-6-luna, OpenAI) receives the instruction, the two camera images with the segments' numbers
drawn on them, a table of the segments' measured sizes and positions, and a reference card with one picture of each
product named in the original LIBERO tasks (made once from the original LIBERO scenes, none of them a LIBERO-PRO test
scene). It answers in a fixed JSON format. Ten tasks are planned per call; each task is planned three times, and up to
five times where the answers disagree; the largest group of agreeing plans wins. All 200 official tasks and the 3
repaired tasks (Section~\ref{sec:zero}) were planned in 69 calls for \$0.61 (70 calls and \$0.6134 in all, counting one
test of the API key on development frames), and the plans were sealed before the run.

\paragraph{Executor.} Each episode runs without any model call. The executor reads only the robot's own sensors
(Section~\ref{sec:sense}), grounds the plan's entities, and executes its steps one by one. A step is a skill call
followed by checks; a failed check triggers a recovery or a retry from another side; when the remaining step budget
runs short, the executor switches to faster motions.

\subsection{Grounding}
\label{sec:ground}

Grounding is the heart of K9D-v2. It connects the plan, which was made from one picture, to every new episode, whose
objects may have moved, been swapped, restyled or put into a different room.

\paragraph{Matching.} Each planned entity carries the 3D points it covered in the first frame, with their colours. In a
new episode, these points are slid over the new point cloud, and each candidate placement is scored by the fraction of
the entity's points that land on observed points of matching colour:
\begin{equation}
\mathrm{fit}(\mathbf{t}) \;=\; \frac{1}{|E|}\sum_{p\in E}\big[\,\exists\, q\in S:\ \lVert p+\mathbf{t}-q\rVert < \delta
\;\wedge\; \mathrm{colour}(p)\approx\mathrm{colour}(q)\,\big],
\end{equation}
where $E$ is the entity's first-frame point set, $S$ the current scene's points, $\mathbf{t}$ a candidate shift,
$[\cdot]$ is 1 when its condition holds and 0 otherwise, and $\delta$ is a few millimetres. The search runs
first near the entity's first-frame position and then, if the fit is poor, over the whole table; a farther match is
taken only when it fits clearly better.

\paragraph{Growing.} The best placement is grown into whole segments of the current view, so that an object seen only
in part in the first frame is recovered whole. Parts of fixtures (a drawer, a knob, a microwave door) are found by
their shape relative to the fixture they belong to.

\paragraph{Three uses of grounding.} The executor grounds (1)~every entity at the start of an episode, (2)~a single
entity again after an empty grasp or a slip, and (3)~the held object itself, from a fresh look after lifting and
before letting go, so that a set-down accounts for how the object really hangs in the fingers.

\subsection{Skills}
\label{sec:skills}

All motion is planned from points, by a small set of general skills; no skill names a task, a scene or an object.
Grasps are chosen from the object's measured shape: rim pinches for bowls and plates, face pinches for boxes, chord
pinches for things wider than the hand opens, and handle grasps for mugs. Placement finds a free spot on or in the
target from its measured floor and walls, and packs several things into one container. Fixture skills open and close
drawers from the measured handle and face, turn a stove knob, swing a microwave door along its arc, and lay a bottle
on a rack. The arm moves under operational-space control with speed limits, a gentler carry while something is held,
and joint-space re-planning wherever a straight-line motion would stretch the elbow straight or drive a joint to its
stop.

\subsection{Checks and Recovery}
\label{sec:checks}

Every skill ends with a check. After a grasp: did the object lift with the hand? While carrying: are the fingers still
apart by the object's width? Before letting go: where is the held object, relative to the hand, in a fresh look? After
a set-down: does the object's measured middle lie on the target? After a drawer push: where is the handle now? When a
check fails, the skill recovers: it grounds the object again and grasps from another side, pushes a neighbour aside,
presses down something that jams a drawer, or pushes once more.

\subsection{What the System Senses}
\label{sec:sense}

The policy reads only the fixed camera and the wrist camera (colour and depth, $256\times256$), the hand pose, the two
finger positions and the joint angles, plus fixed calibration (the cameras' lenses and poses and the robot's own
model). One module is the only gate between the simulator and the policy, so no object pose, name, shape,
segmentation mask, region or goal can reach it. Compared with the published VLA results, which use the two colour
images, K9D-v2 adds the depth channel of the same two cameras.

\section{Why Grounding}
\label{sec:why}

In this section we compare grounding with the learned end-to-end mapping that dominates robot manipulation, along
three desiderata that LIBERO-PRO makes concrete.

The first is \textbf{invariance to where things are}. A policy that maps pixels to motor commands must learn, from
demonstrations, both what to reach for and where it was during training. When the layout changes (LIBERO-PRO's Pos
and Task perturbations), the learned mapping still points to the old places: the VLAs on the official leaderboard average 0
to 11\% there~\citep{zhou2025liberopro}, and the best published VLA 56\%~\citep{ragevla}. K9D-v2 never stores a position. The plan names an object, and grounding finds
it wherever it now stands, so position and task changes cost almost nothing (\GPosTask\% on Pos+Task).

The second is \textbf{invariance to how things look and how the request is worded}. Learned policies do well here
(they were trained on many appearances and phrasings), and so does K9D-v2, because the language model reads the new
wording once and the geometry of a restyled object is still measured, not recognized from memory.

The third is \textbf{knowing when something went wrong}. An end-to-end policy has no explicit notion of failure; if
the bowl slips, the next action is computed exactly as before. Every K9D-v2 skill ends with a check, and recovery is
part of the episode. Table~\ref{tab:why} summarizes the comparison.

\begin{table}[t]
\centering
\small
\caption{Learned end-to-end policies, language-model-in-the-loop systems and K9D-v2. Model calls are per episode at
test time. ``What a moved object breaks'' refers to LIBERO-PRO's position and task perturbations.}
\label{tab:why}
\begin{tabular}{@{}lccc@{}}
\toprule
 & End-to-end VLA & Language model in the loop & K9D-v2 (ours) \\
\midrule
Robot demonstrations & pretraining + 50 per LIBERO task & few or none & \textbf{none} \\
Model calls per episode & one per control step & many (per step or replan) & \textbf{zero} \\
What a moved object breaks & the remembered trajectory & nothing (re-perceived) & \textbf{nothing (re-grounded)} \\
Failure detection & implicit & through the model & \textbf{explicit, after every skill} \\
Inspectable decisions & no & partly (text) & \textbf{yes (plan file and logs)} \\
\bottomrule
\end{tabular}
\end{table}

As a side benefit, grounding makes the system's decisions readable. Every episode's log says which segment was taken
for which entity, which grasp was planned, which check failed and how it recovered; Section~\ref{sec:failures} uses
these logs to explain every class of failure.

\section{Development and Protocol}
\label{sec:protocol}

This section describes how K9D-v2 was built and how it was evaluated.

\subsection{Data}
K9D-v2 is not trained. It uses no robot demonstrations and no LIBERO data. It was developed on LIBERO-PRO's own 200
tasks, but never on their official initial states (apart from the stopped first run of Section~\ref{sec:transparency}):
every development episode uses a fresh random layout generated by the environment from a development seed (seeds
9801--9871). The planner read the official first frames once, on 2 December 2026, and its plans were then sealed.
Until the stopped run, development used plans made from development frames; after it, the development rounds ran the
sealed official plans, with their first-frame points, on development seeds.

\subsection{Hardware and Schedule}
The official run used one cloud machine with 2 CPU cores, 8~GB of memory and no GPU, with three episodes in parallel. It started on
3 December 2026 at 15:29 IST and finished on 5 December 2026 at 02:45 IST (35 hours 16 minutes for 10{,}000 episodes;
an episode took 32.9~seconds on average).

\subsection{The General-Fix Rule}
Every change to the code had to be a general rule (no task, scene or object named) and was logged with the failure
that prompted it, its root cause and a paired test: the same development episodes with and without the change, kept
only if it gained more than it lost. Of the 44 changes logged in the final development phase, 22 were kept and 22
were rejected. Three development rounds (one episode of each of the 200 tasks on a new seed) with the near-final
code scored 98.5\%, 95.9\% and 97.9\% on the 195 tasks outside Section~\ref{sec:zero} (97.4\% on average); the
official run scored \NonZero\% on the same tasks.

\subsection{Freezing and Sealing}
The plan files and the first frames were hashed (SHA-256) when made, on 2 December 2026, and checked again when the
code was frozen. The frozen code, the plans, the frames and the package versions were hashed in a manifest before the
first episode, and again after the last: all 64 code files, and the hash of the whole code tree, are identical in the two manifests. No model was called
during the run; the API key was not present in its environment. A watchdog checked every 5 minutes that the run was
alive and resumed it at the first unfinished episode when it stopped. The seal file, both manifests, the record of every
planner call and the watchdog log are public: \href{https://github.com/Aarav-111/Humanoid-Operating-System/blob/main/Benchmarks/LIBERO-PRO/K9D-v2/proof/SEAL.txt}{\texttt{SEAL.txt}}, \href{https://github.com/Aarav-111/Humanoid-Operating-System/blob/main/Benchmarks/LIBERO-PRO/K9D-v2/results/manifest_start.json}{\texttt{manifest\_start.json}},
\href{https://github.com/Aarav-111/Humanoid-Operating-System/blob/main/Benchmarks/LIBERO-PRO/K9D-v2/results/manifest_end.json}{\texttt{manifest\_end.json}}, \href{https://github.com/Aarav-111/Humanoid-Operating-System/blob/main/Benchmarks/LIBERO-PRO/K9D-v2/proof/planner_usage.jsonl}{\texttt{planner\_usage.jsonl}} and \href{https://github.com/Aarav-111/Humanoid-Operating-System/blob/main/Benchmarks/LIBERO-PRO/K9D-v2/logs/watchdog.log}{\texttt{watchdog.log}}.

\section{Results}
\label{sec:results}

\subsection{Main Result}

Table~\ref{tab:main} compares K9D-v2 with published LIBERO-PRO results (literature checked on
5 December 2026). On the benchmark's own total over the 20 cells, K9D-v2 reaches \Total\%, against 73\% for the best published VLA and 53\% for the best model on the official leaderboard. On the 16 cells without the Env perturbation,
which some papers report instead, it reaches \SixteenCell\%, against 84.4\% for the strongest system there. The language-model agent of Section~2 was evaluated only on the Pos and
Task perturbations, with ten initial states per task (Table~\ref{tab:main}, last block). On those two perturbation types
K9D-v2 reaches 94.1\% over 4{,}000 episodes, above the 92.6\% (741 of 800 episodes) of Harness VLA with GPT-6 Astra as its
planner~\citep[Appendix~H]{harnessvla}. That agent calls GPT-6 Astra throughout every episode; K9D-v2's planner, GPT-6 Luna, costs
100 times less per token~\citep{openaipricing} and made 69 calls for the whole benchmark.

Every K9D-v2 number in this section can be recomputed from the \href{https://github.com/Aarav-111/Humanoid-Operating-System/blob/main/Benchmarks/LIBERO-PRO/K9D-v2/results/official_eval.jsonl}{official evaluation log} (one line per
episode, with its task, initial state, result and video) and seen in the \href{https://github.com/Aarav-111/Humanoid-Operating-System/tree/main/Benchmarks/LIBERO-PRO/K9D-v2/videos/episodes}{episode videos}.

\begin{table}[t]
\centering
\small
\caption{LIBERO-PRO results. Total: the benchmark's mean over its 20 suite-by-perturbation cells (16 where a model has
no Env results). Group columns as reported by RageVLA~\citep{ragevla}: means over the named perturbation types. The middle block reports results averaged differently, as published. The last block lists a language-model agent
evaluated on the Pos and Task perturbations only, with 10 initial states per task; K9D-v2's value there is its mean
over the same eight cells, with all 50 official initial states.}
\label{tab:main}
\begin{tabular}{@{}llcccc@{}}
\toprule
Model & Kind & Total & Obj+Sem & Pos+Task & Pos+Task+Env \\
\midrule
NORA~\citep{zhou2025liberopro} & VLA & 0.40 & 0.78 & 0.00 & -- \\
MolmoAct~\citep{zhou2025liberopro} & VLA & 0.41 & 0.81 & 0.01 & -- \\
$\pi_0$~\citep{zhou2025liberopro} & VLA & 0.44 & 0.90 & 0.00 & 0.13 \\
X-VLA~\citep{zhou2025liberopro} & VLA & 0.46 & 0.88 & 0.04 & -- \\
OpenVLA~\citep{zhou2025liberopro} & VLA & 0.52 & 0.95 & 0.00 & 0.23 \\
$\pi_{0.5}$~\citep{zhou2025liberopro} & VLA & 0.53 & \textbf{0.96} & 0.11 & 0.25 \\
RageVLA n1~\citep{ragevla} & VLA & 0.73 & 0.82 & 0.56 & 0.66 \\
\textbf{K9D-v2 (ours)} & plan once, ground always & \textbf{0.938} & 0.937 & \textbf{0.941} & \textbf{0.939} \\
\midrule
\multicolumn{6}{@{}l}{\emph{Four perturbation types (Obj, Pos, Sem, Task), means as published}} \\
Tang et al.~\citep{tang2026reasoning} & reasoning model & \multicolumn{4}{c}{0.621} \\
GAM~\citep{gam2026} & grounded policy & \multicolumn{4}{c}{0.61} \\
MFM-VLA~\citep{mfmvla2026} & VLA + external model & \multicolumn{4}{c}{0.698} \\
MFM-VLA + Code Policy~\citep{mfmvla2026} & VLA + code policy & \multicolumn{4}{c}{0.844} \\
\textbf{K9D-v2 (ours)} & plan once, ground always & \multicolumn{4}{c}{\textbf{0.939}} \\
\midrule
\multicolumn{6}{@{}l}{\emph{Language-model agent: Pos and Task perturbations only, 10 initial states per task, as published}} \\
Harness VLA + GPT-6 Astra~\citep{harnessvla} & agent + frozen VLA & & & 0.926 & \\
\textbf{K9D-v2 (ours)} & plan once, ground always & & & \textbf{0.941} & \\
\bottomrule
\end{tabular}
\end{table}

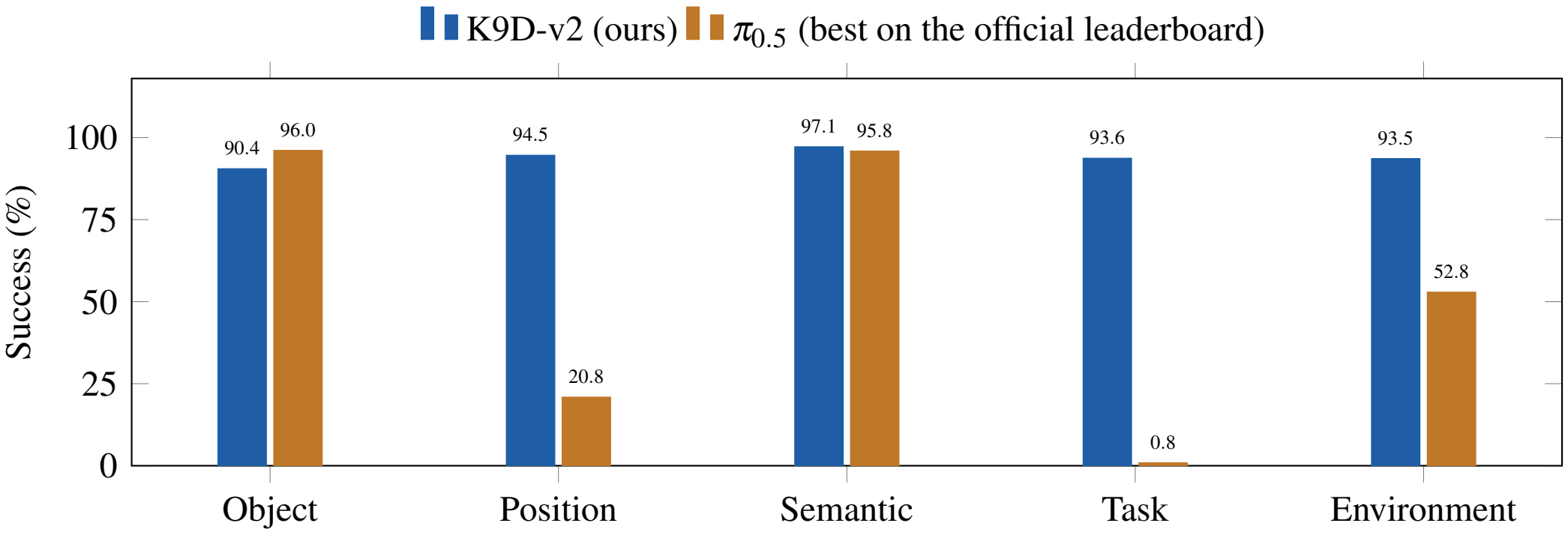
\begin{figure}[t]
\centering
\begin{tikzpicture}
\begin{axis}[
  ybar, bar width=12pt, width=0.86\linewidth, height=5.0cm,
  ymin=0, ymax=118, ytick={0,25,50,75,100}, ylabel={Success (\%)}, ylabel style={font=\small},
  symbolic x coords={Obj,Pos,Sem,Task,Env}, xtick=data,
  xticklabels={Object,Position,Semantic,Task,Environment}, xticklabel style={font=\small},
  yticklabel style={font=\small},
  nodes near coords={\pgfmathprintnumber[fixed,fixed zerofill,precision=1]{\pgfplotspointmeta}}, nodes near coords style={font=\tiny},
  legend style={font=\small, at={(0.5,1.04)}, anchor=south, legend columns=2, draw=none},
  enlarge x limits=0.12]
\addplot[fill=ours, draw=ours] coordinates {(Obj,\PObj) (Pos,\PPos) (Sem,\PSem) (Task,\PTask) (Env,\PEnv)};
\addplot[fill=base, draw=base] coordinates {(Obj,96.0) (Pos,20.8) (Sem,95.8) (Task,0.8) (Env,52.8)};
\legend{K9D-v2 (ours), $\pi_{0.5}$ (best on the official leaderboard)}
\end{axis}
\end{tikzpicture}
\caption{Success by perturbation type, averaged over the four suites. K9D-v2 stays above 90\% on all five types; the VLA
holds the appearance and wording changes it was trained for and collapses when objects move or the task changes.
$\pi_{0.5}$ values are means of its published per-suite results~\citep{zhou2025liberopro}.}
\label{fig:pert}
\end{figure}

Figure~\ref{fig:pert} shows the pattern behind the totals. K9D-v2 scores between \PObj\% and \PSem\% on every
perturbation type. The best VLA on the leaderboard scores 96\% on object and semantic changes, about 21\% on position
changes and almost zero on task changes. The difference is exactly the one Section~\ref{sec:why} predicts: a plan over
named entities does not care where the entities are.

\subsection{Robustness by Suite and Perturbation}

Table~\ref{tab:grid} breaks the result down into the 20 cells. Fourteen cells are at or above 93\%, and \Perfect\ of
the 200 tasks succeeded in all 50 episodes. The weakest suite is LIBERO-10 (\SLong\%), whose long tasks chain two to
four skills within 520 steps, so that one slow or failed step can exhaust the budget.

\begin{table}[t]
\centering
\small
\caption{K9D-v2 success (\%) by suite and perturbation type (500 episodes per cell, 10{,}000 in all). The zero-score
tasks of Section~\ref{sec:zero} are included, as in the benchmark's own score. Each cell can be recomputed from the official
evaluation log (Appendix~\ref{app:verify}).}
\label{tab:grid}
\begin{tabular}{@{}lcccccc@{}}
\toprule
Suite & Obj & Pos & Sem & Task & Env & Suite mean \\
\midrule
LIBERO-Goal & 90.6 & 98.8 & 99.4 & 93.0 & 99.0 & 96.2 \\
LIBERO-Spatial & 95.2 & 96.6 & 93.8 & 97.0 & 94.6 & 95.4 \\
LIBERO-10 & 77.0 & 82.6 & 95.2 & 84.4 & 91.0 & 86.0 \\
LIBERO-Object & 98.6 & 100.0 & 100.0 & 100.0 & 89.2 & 97.6 \\
\midrule
All suites & 90.4 & 94.5 & 97.1 & 93.6 & 93.5 & \textbf{93.8} \\
 
\bottomrule
\end{tabular}
\end{table}

\subsection{Where It Fails}
\label{sec:failures}

Of the 620 failed episodes, 250 belong to the five zero-score tasks discussed below. The other \FailNonZero\ are spread
over \FailTasks\ tasks; \BelowForty\ tasks scored below 40 of 50. The logs give the cause of each. By the executor's own account, \FailSteps\
ran out of steps, \FailGoal\ finished the plan without meeting the goal, \FailGrasp\ could not grasp an object,
\FailSlip\ dropped it, and \FailDied\ was lost to the machine (Section~\ref{sec:transparency}). Five causes account for
most of them:

\begin{itemize}[leftmargin=*,itemsep=1pt]
\item \textbf{Reach.} A bowl or plate on top of the tall cabinet sits at the edge of the arm's reach. The arm must
stretch nearly straight, the carry stalls at the elbow's limit, and the recovery motions shake the object loose
(spatial task 4 in three variants: 33, 38 and 29 of 50; the plate onto the cabinet: 30 of 50).
\item \textbf{Drawers.} Opening a drawer and then filling it can exceed the step budget when the first pull slips off a
thin handle (25, 41, 43 and 40 of 50 in four drawer tasks).
\item \textbf{Far-moved objects.} In one environment variant the book starts far from its first-frame position; when
grounding takes a different object, the grasp cannot lift it (28 of 50).
\item \textbf{Two identical objects at the edge of reach.} Setting a second moka pot beside the first on a far stove
needs the wrist past its stop or the elbow fully straight (29 of 50).
\item \textbf{A larger bowl.} With the bigger bowl of one object variant, the cream cheese sometimes rests on the rim
instead of inside (39 of 50).
\end{itemize}

None of these is a perception collapse of the kind LIBERO-PRO exposes in learned policies; they are limits of reach,
time and grasp, and each points to a general improvement of a skill. The video of every failed episode is public, one
folder per task (\href{https://github.com/Aarav-111/Humanoid-Operating-System/tree/main/Benchmarks/LIBERO-PRO/K9D-v2/videos/episodes}{\texttt{videos/episodes}}), with the executor's log of each episode (\href{https://github.com/Aarav-111/Humanoid-Operating-System/tree/main/Benchmarks/LIBERO-PRO/K9D-v2/logs}{\texttt{logs}}).

\subsection{Transparency}
\label{sec:transparency}

\paragraph{The zero-score tasks.}
\label{sec:zero}
Five tasks scored 0 of 50 and are included in the headline \Total\%. Three of them have defects in their published
task files: in \texttt{object\_env-2} the bottle starts sunk inside the table, in \texttt{10\_task-8} the goal does not
match the instruction, and \texttt{10\_object-9} contains a broken object. The other two are not benchmark defects:
K9D-v2 never solved them in development. In \texttt{10\_object-0} the two cans together (10.6 and 6.7~cm) are wider
than the basket's floor (13~cm), and in \texttt{10\_swap-9} our system cannot bring the mug in through the microwave's
opening in the swapped layout. Without the three defective tasks the score is \NoDefect\%; without all five it is
\NonZero\% (\NonZeroCount\ of 9{,}750). The videos of all 250 episodes of these five tasks are public:
\href{https://github.com/Aarav-111/Humanoid-Operating-System/tree/main/Benchmarks/LIBERO-PRO/K9D-v2/videos/episodes/libero_object_env-2}{\texttt{object\_env-2}}, \href{https://github.com/Aarav-111/Humanoid-Operating-System/tree/main/Benchmarks/LIBERO-PRO/K9D-v2/videos/episodes/libero_10_task-8}{\texttt{10\_task-8}},
\href{https://github.com/Aarav-111/Humanoid-Operating-System/tree/main/Benchmarks/LIBERO-PRO/K9D-v2/videos/episodes/libero_10_object-9}{\texttt{10\_object-9}}, \href{https://github.com/Aarav-111/Humanoid-Operating-System/tree/main/Benchmarks/LIBERO-PRO/K9D-v2/videos/episodes/libero_10_object-0}{\texttt{10\_object-0}} and
\href{https://github.com/Aarav-111/Humanoid-Operating-System/tree/main/Benchmarks/LIBERO-PRO/K9D-v2/videos/episodes/libero_10_swap-9}{\texttt{10\_swap-9}}.

\paragraph{Repaired tasks.} The three defective tasks were also run in repaired form (the defect corrected in the task
file, everything else unchanged), separately and with the same frozen code; they are never mixed into the headline.
\ifnum\RepDone=1
This run, on 5 December 2026 after the official run, scored \RepCount\ (\RepPct\%): \texttt{object\_env-2}
\RepObjEnvTwo, \texttt{10\_task-8} \RepTenTaskEight\ and \texttt{10\_object-9} \RepTenObjNine\ (its four failures ran
out of steps). For reference only, and not as a LIBERO-PRO score: with these results in place of the three defective
tasks, the total would be \RepTotal\%. Its log and videos: \href{https://github.com/Aarav-111/Humanoid-Operating-System/tree/main/Benchmarks/LIBERO-PRO/K9D-v2/results/repaired}{\texttt{results/repaired}},
\href{https://github.com/Aarav-111/Humanoid-Operating-System/tree/main/Benchmarks/LIBERO-PRO/K9D-v2/videos/repaired}{\texttt{videos/repaired}}.
\else
\fi

\paragraph{An earlier, stopped run.} A first official run with an earlier version of the code started on 3 December
2026 at 06:38 IST and was stopped by the author at 10:19 IST, after 877 episodes (759 successes, 86.6\%), mostly from
the first task of each suite. Its code, plans, logs and results are kept unchanged in the repository
(\href{https://github.com/Aarav-111/Humanoid-Operating-System/tree/main/Benchmarks/LIBERO-PRO/K9D-v2/logs/stopped_first_run}{\texttt{logs/stopped\_first\_run}}). Seventeen changes
were then tested on development seeds and eleven were kept; four of the kept ones were prompted by failures seen in the
stopped run's episodes (a drawer handle, a drawer's reference points, and the ``bowl not between the plate and the
ramekin'' task), each first reproduced on development seeds and written as a general rule. The plans were not changed.
The run reported here is the second official run.

\paragraph{The machine.} The cloud machine restarted twice during the run (4 December, 05:06 and 14:19 IST). Each time
the watchdog resumed the run at the first unfinished episode: episodes cut off by a restart were run again from their
start, and no finished episode was lost or repeated. One episode
(\texttt{10\_env-4}, initial state 13) was recorded as a failure after its process was killed twice by the operating
system, as the protocol requires. The \href{https://github.com/Aarav-111/Humanoid-Operating-System/blob/main/Benchmarks/LIBERO-PRO/K9D-v2/logs/watchdog.log}{watchdog log} records both resumes.

\paragraph{Limits of the comparison.} K9D-v2 and the learned policies in Table~\ref{tab:main} are different kinds of
systems. (1)~K9D-v2 uses the depth channel of the two cameras; the published VLA results use colour only. (2)~Its
planner is a large general-purpose language model, called before the run. (3)~Its skills are engineered, not learned,
and were developed on LIBERO-PRO's tasks (on random layouts; the official initial states only in the stopped first
run). (4)~Each task's plan was made from the first frame of its episode 0, so in 1 of a task's 50 episodes the planner
had seen the exact starting layout. (5)~The last development rounds ran the sealed official plans on development
layouts, so the final changes were tested with the same plans as the official run. (6)~The GPT-6 Astra agent in
Table~\ref{tab:main} was run on a subset (two perturbation types, ten initial states per task) with its own step budget,
so its number and ours are not directly comparable. The result shows that LIBERO-PRO's tasks can be solved reliably by a system that grounds what it is
asked to do in what it sees and checks its own actions; it does not show that such a system is better than a learned
policy on every kind of task.

\section{From Simulation to the Physical World: HOS}
\label{sec:hos}

K9D-v2 is the simulation version of the task layer of the Humanoid Operating System (HOS), Prolabs Robotics'
open-source robot software~\citep{hosrepo}. The plan-once, ground-always loop does not depend on the simulator: on
hardware, the sensing gate of Section~\ref{sec:sense} becomes a calibrated camera and the motor encoders, and the skills
become the arm's own kinematics. HOS already runs the K9D planner on Prolabs' low-cost hardware: Shell-X, a gantry
robot on an Arduino Uno with a CNC Shield and custom firmware, AprilTag-based camera positioning and a custom linear
gripper, with about 30~cm of reach. Unlike VLA models such as OpenVLA (7 billion parameters~\citep{kim2024openvla}),
which need a GPU to run in real time, K9D needs no GPU: its one model, the planner, is called through an API once per
task, and everything else runs on the CPU (the official run of this paper used a 2-core cloud machine with no GPU).
To run HOS on hardware, a laptop and the robot assembly are all that is needed; the assembly costs under INR 3{,}000
(about US\$31). Official test videos of the physical robots are on the Prolabs Robotics YouTube
channel~\citep{prolabsyt}, including a compilation of HOS 1.5 performing tasks~\citep{hosvideo}. The next platform, the HOS 2.0 arm, planned for early 2027, has four stepper-driven joints, a
stepper-driven gripper and 45~cm of reach.
What does not transfer for free is the simulator's clean depth and contact physics; bringing the checks and recoveries
that make K9D-v2 robust in simulation to these physical arms, and measuring them there under the same kind of protocol,
is our next step.

\section{Conclusion}

In this work, we presented K9D-v2, the first manipulation system, to our knowledge, to exceed 90\% on the full official LIBERO-PRO protocol,
replacing the learned motor policy at the core of current systems with grounding: a plan made once per task over named
objects, found again in every episode and acted on by checked geometric skills.

On the full official protocol, 10{,}000 episodes with frozen code and sealed plans, K9D-v2 achieves \Total\%, more than
20 points above the best published VLA result, and stays between \PObj\% and \PSem\% across every perturbation type.
On the perturbations shared with a GPT-6 Astra agent it scores higher (94.1\% against 92.6\%), with a planner 100 times
cheaper per token that is never called during an episode. It
needs no robot demonstrations, no training, no GPU, and no model call during an episode; planning all tasks cost \$0.61.

We are excited about the future of grounding-based robots. We plan to extend K9D-v2 to longer tasks and tighter
reach, to make its skills learn from their own logged failures, and to carry the same protocol to physical hardware
through HOS. The code, the sealed plans, and the official logs and videos of all 10{,}000 episodes are public, so every
number in this paper can be checked: \url{https://github.com/Aarav-111/Humanoid-Operating-System/tree/main/Benchmarks/LIBERO-PRO/K9D-v2} (Appendix~\ref{app:verify}).

\paragraph{Use of AI tools.} The planner inside K9D-v2 is gpt-6-luna (OpenAI), used as described in
Section~\ref{sec:planner}. The system's code, the experiments, the analysis and drafts of this paper were developed
with the help of Claude (Anthropic), working under the author's direction; the author defined the goals, the rules of
the evaluation and the general-fixes-only policy, and reviewed the results.

\paragraph{Acknowledgements.} We thank the LIBERO and LIBERO-PRO authors for releasing their benchmarks, task files
and leaderboard. The title nods to Vaswani et al.~\citep{vaswani2017attention}.

\clearpage
\appendix
\section{Per-Task Results}
\label{app:pertask}
Successes out of 50 for each of the 200 tasks (task index 0--9 within each suite-by-perturbation cell), and the cell
mean in \%. $^{d}$: defective task file; $^{z}$: never solved in development (Section~\ref{sec:zero}).

{\footnotesize
\begin{longtable}{@{}ll*{10}{c}c@{}}
\toprule
Suite & Pert. & 0 & 1 & 2 & 3 & 4 & 5 & 6 & 7 & 8 & 9 & Mean \\
\midrule
\endhead
Goal & Obj & 46 & 50 & 50 & 25 & 50 & 44 & 39 & 50 & 49 & 50 & 90.6 \\
Goal & Pos & 49 & 50 & 50 & 50 & 50 & 45 & 50 & 50 & 50 & 50 & 98.8 \\
Goal & Sem & 50 & 50 & 50 & 49 & 50 & 48 & 50 & 50 & 50 & 50 & 99.4 \\
Goal & Task & 50 & 44 & 50 & 41 & 30 & 50 & 50 & 50 & 50 & 50 & 93.0 \\
Goal & Env & 50 & 50 & 50 & 49 & 50 & 46 & 50 & 50 & 50 & 50 & 99.0 \\
\midrule
Spatial & Obj & 48 & 50 & 50 & 50 & 33 & 50 & 49 & 50 & 46 & 50 & 95.2 \\
Spatial & Pos & 50 & 45 & 50 & 50 & 38 & 50 & 50 & 50 & 50 & 50 & 96.6 \\
Spatial & Sem & 48 & 50 & 50 & 50 & 29 & 50 & 50 & 47 & 45 & 50 & 93.8 \\
Spatial & Task & 38 & 49 & 48 & 50 & 50 & 50 & 50 & 50 & 50 & 50 & 97.0 \\
Spatial & Env & 46 & 50 & 50 & 50 & 48 & 46 & 50 & 44 & 50 & 39 & 94.6 \\
\midrule
LIBERO-10 & Obj & 0$^{z}$ & 49 & 50 & 49 & 45 & 50 & 48 & 48 & 46 & 0$^{d}$ & 77.0 \\
LIBERO-10 & Pos & 46 & 46 & 50 & 50 & 48 & 44 & 50 & 50 & 29 & 0$^{z}$ & 82.6 \\
LIBERO-10 & Sem & 48 & 50 & 50 & 46 & 45 & 40 & 50 & 50 & 48 & 49 & 95.2 \\
LIBERO-10 & Task & 49 & 50 & 50 & 43 & 50 & 45 & 44 & 50 & 0$^{d}$ & 41 & 84.4 \\
LIBERO-10 & Env & 47 & 47 & 50 & 40 & 46 & 28 & 50 & 50 & 49 & 48 & 91.0 \\
\midrule
Object & Obj & 44 & 50 & 50 & 50 & 50 & 50 & 50 & 49 & 50 & 50 & 98.6 \\
Object & Pos & 50 & 50 & 50 & 50 & 50 & 50 & 50 & 50 & 50 & 50 & 100.0 \\
Object & Sem & 50 & 50 & 50 & 50 & 50 & 50 & 50 & 50 & 50 & 50 & 100.0 \\
Object & Task & 50 & 50 & 50 & 50 & 50 & 50 & 50 & 50 & 50 & 50 & 100.0 \\
Object & Env & 50 & 48 & 0$^{d}$ & 50 & 50 & 50 & 50 & 48 & 50 & 50 & 89.2 \\
 
\bottomrule
\end{longtable}
}

\section{Run Record}
\begin{longtable}{@{}p{0.27\linewidth}p{0.68\linewidth}@{}}
\toprule
Item & Value \\
\midrule
Benchmark & LIBERO-PRO, \url{https://github.com/Zxy-MLlab/LIBERO-PRO}, commit \texttt{eafdb809426b}, task files as published \\
Episodes & 200 tasks $\times$ 50 official initial states (trial $k$ uses initial state $k$), 10{,}000 in all \\
Success & the environment's own goal check, nothing else \\
Change to the environment & the two cameras also return depth \\
Planner & gpt-6-luna; 69 planning calls (\$0.6098) and 1 key test: 70 calls, \$0.6134; 2 December 2026 \\
Plans and frames & SHA-256 hashes in the repository's seal file; plans hash \texttt{256b9763e3e5}, frames hash \texttt{dd58b8e7ef82} \\
Code & 64 Python files, hashed in \texttt{manifest\_start.json} (3 Dec 15:26 IST) and \texttt{manifest\_end.json} (5 Dec 02:47 IST): identical \\
Run & 3 Dec 2026 15:29 IST to 5 Dec 2026 02:45 IST, one cloud machine, three episodes in parallel \\
Interruptions & two machine restarts (4 Dec 05:06 and 14:19 IST), resumed by the watchdog; one episode lost to the machine and counted as a failure \\
Stopped first run & 3 Dec 06:38--10:19 IST, 877 episodes, 759 successes (86.6\%), kept unchanged \\
Repository folder & \href{https://github.com/Aarav-111/Humanoid-Operating-System/tree/main/Benchmarks/LIBERO-PRO/K9D-v2}{\texttt{Benchmarks/LIBERO-PRO/K9D-v2}} (Appendix~\ref{app:verify}) \\
Data on Hugging Face & \raggedright\url{https://huggingface.co/datasets/Aarav111/HOS-LIBERO-Pro-Results}: the scores, logs, frozen code, report and this paper, with SHA-256 checksums \tabularnewline
\bottomrule
\end{longtable}

\section{Verify It Yourself}
\label{app:verify}
Every file below is in the repository folder \href{https://github.com/Aarav-111/Humanoid-Operating-System/tree/main/Benchmarks/LIBERO-PRO/K9D-v2}{\texttt{Benchmarks/LIBERO-PRO/K9D-v2}}. Its README gives the same
list with a step-by-step checking guide (\href{https://github.com/Aarav-111/Humanoid-Operating-System/blob/main/Benchmarks/LIBERO-PRO/K9D-v2/README.md\#14-how-to-check-it}{Section~14 of the README}). The main files are also on Hugging Face (last row).

\begin{longtable}{@{}>{\raggedright\arraybackslash}p{0.25\linewidth}>{\raggedright\arraybackslash}p{0.70\linewidth}@{}}
\toprule
What & Where, and what it lets you check \\
\midrule
\endhead
Official evaluation log & \href{https://github.com/Aarav-111/Humanoid-Operating-System/blob/main/Benchmarks/LIBERO-PRO/K9D-v2/results/official_eval.jsonl}{\texttt{results/official\_eval.jsonl}}: one line per episode (suite, task, initial state, success, video), 10{,}000 lines. Every number in Section~\ref{sec:results} follows from it. \\
Run log and score & \href{https://github.com/Aarav-111/Humanoid-Operating-System/blob/main/Benchmarks/LIBERO-PRO/K9D-v2/results/run_log.txt}{\texttt{results/run\_log.txt}}, \href{https://github.com/Aarav-111/Humanoid-Operating-System/blob/main/Benchmarks/LIBERO-PRO/K9D-v2/results/SCORE.txt}{\texttt{results/SCORE.txt}} \\
Episode videos & \href{https://github.com/Aarav-111/Humanoid-Operating-System/tree/main/Benchmarks/LIBERO-PRO/K9D-v2/videos/episodes}{\texttt{videos/episodes}}: one video per episode, one folder per task; checksums in \href{https://github.com/Aarav-111/Humanoid-Operating-System/blob/main/Benchmarks/LIBERO-PRO/K9D-v2/videos/SHA256SUMS.txt}{\texttt{videos/SHA256SUMS.txt}} \\
The whole run as one film & \href{https://github.com/Aarav-111/Humanoid-Operating-System/tree/main/Benchmarks/LIBERO-PRO/K9D-v2/videos/grid}{\texttt{videos/grid}}: all 10{,}000 episodes, 20 per screen, in five parts; highlights in \href{https://github.com/Aarav-111/Humanoid-Operating-System/blob/main/Benchmarks/LIBERO-PRO/K9D-v2/videos/highlights.mp4}{\texttt{videos/highlights.mp4}} \\
Episode logs & \href{https://github.com/Aarav-111/Humanoid-Operating-System/tree/main/Benchmarks/LIBERO-PRO/K9D-v2/logs}{\texttt{logs}}: the executor's log of every episode and the evaluation logs (tar archives), and the watchdog log \\
Sealed plans & \href{https://github.com/Aarav-111/Humanoid-Operating-System/blob/main/Benchmarks/LIBERO-PRO/K9D-v2/proof/plans_official.json}{\texttt{proof/plans\_official.json}}, with their hashes in \href{https://github.com/Aarav-111/Humanoid-Operating-System/blob/main/Benchmarks/LIBERO-PRO/K9D-v2/proof/SEAL.txt}{\texttt{proof/SEAL.txt}}; made on 2 December 2026, before the run \\
Every planner call & \href{https://github.com/Aarav-111/Humanoid-Operating-System/blob/main/Benchmarks/LIBERO-PRO/K9D-v2/proof/planner_usage.jsonl}{\texttt{proof/planner\_usage.jsonl}}: the 69 planning calls, with tokens and cost \\
Frozen code & \href{https://github.com/Aarav-111/Humanoid-Operating-System/tree/main/Benchmarks/LIBERO-PRO/K9D-v2/code}{\texttt{code}}: the code as run, with \href{https://github.com/Aarav-111/Humanoid-Operating-System/blob/main/Benchmarks/LIBERO-PRO/K9D-v2/code/SHA256SUMS.txt}{checksums}; the hashes before and after the run in \href{https://github.com/Aarav-111/Humanoid-Operating-System/blob/main/Benchmarks/LIBERO-PRO/K9D-v2/results/manifest_start.json}{\texttt{manifest\_start.json}} and \href{https://github.com/Aarav-111/Humanoid-Operating-System/blob/main/Benchmarks/LIBERO-PRO/K9D-v2/results/manifest_end.json}{\texttt{manifest\_end.json}} \\
Protocol and development & \href{https://github.com/Aarav-111/Humanoid-Operating-System/blob/main/Benchmarks/LIBERO-PRO/K9D-v2/proof/OFFICIAL_RUN_PROTOCOL.md}{protocol}, \href{https://github.com/Aarav-111/Humanoid-Operating-System/blob/main/Benchmarks/LIBERO-PRO/K9D-v2/proof/DEVLOG_2026-12-02.md}{development log}, \href{https://github.com/Aarav-111/Humanoid-Operating-System/blob/main/Benchmarks/LIBERO-PRO/K9D-v2/proof/FIX_LOG_2026-12-03.md}{fix log}, \href{https://github.com/Aarav-111/Humanoid-Operating-System/blob/main/Benchmarks/LIBERO-PRO/K9D-v2/proof/dev_rounds.json}{development rounds} \\
Repaired run (separate) & \href{https://github.com/Aarav-111/Humanoid-Operating-System/tree/main/Benchmarks/LIBERO-PRO/K9D-v2/results/repaired}{\texttt{results/repaired}}, \href{https://github.com/Aarav-111/Humanoid-Operating-System/tree/main/Benchmarks/LIBERO-PRO/K9D-v2/videos/repaired}{\texttt{videos/repaired}} \\
Stopped first run & \href{https://github.com/Aarav-111/Humanoid-Operating-System/tree/main/Benchmarks/LIBERO-PRO/K9D-v2/logs/stopped_first_run}{\texttt{logs/stopped\_first\_run}}: its code, plans, logs and results, unchanged \\
Run report & \href{https://github.com/Aarav-111/Humanoid-Operating-System/blob/main/Benchmarks/LIBERO-PRO/K9D-v2/report/K9D-v2_LIBERO-PRO_Report.pdf}{\texttt{report/K9D-v2\_LIBERO-PRO\_Report.pdf}} \\
This paper & \href{https://github.com/Aarav-111/Humanoid-Operating-System/tree/main/Benchmarks/LIBERO-PRO/K9D-v2/paper}{\texttt{paper}}: PDF, LaTeX source and Markdown \\
Benchmark & \url{https://github.com/Zxy-MLlab/LIBERO-PRO}, commit \texttt{eafdb809426b} \\
Physical robot test videos & \url{https://www.youtube.com/@prolabsrobotics} \\
Data on Hugging Face & \href{https://huggingface.co/datasets/Aarav111/HOS-LIBERO-Pro-Results}{\texttt{Aarav111/HOS-LIBERO-Pro-Results}}: the scores, the evaluation and episode logs, the frozen code, the run report and this paper, byte-for-byte the same as in the repository, with SHA-256 checksums and a citation entry \\
\bottomrule
\end{longtable}

\end{document}